\documentclass{article}
\pdfoutput=1
\newif\ifanonymous
\anonymousfalse
\usepackage{iclr2027_conference,times}
\ifanonymous\else\iclrfinalcopy\fi
\usepackage[T1]{fontenc}

\usepackage{amsmath,amsfonts,bm}

\def\eqref#1{equation~\ref{#1}}

\def\1{\bm{1}}

\DeclareMathAlphabet{\mathsfit}{\encodingdefault}{\sfdefault}{m}{sl}
\SetMathAlphabet{\mathsfit}{bold}{\encodingdefault}{\sfdefault}{bx}{n}

\PassOptionsToPackage{hyphens}{url}
\usepackage{hyperref}
\usepackage{url}
\usepackage{booktabs}
\usepackage{array}
\usepackage{graphicx}
\usepackage{multirow}
\newcommand{\NTotal}{33,735}
\newcommand{\NArtifact}{29,891}
\newcommand{\NCatalog}{3,844}
\newcommand{\NArtYes}{10,271}
\newcommand{\NArtNo}{17,995}
\newcommand{\NArtUnclear}{1,625}
\newcommand{\NArtLevelled}{2,555}
\newcommand{\NArtMeta}{610}
\newcommand{\NArtUnclassified}{7,106}
\newcommand{\NCatYes}{3,838}
\newcommand{\NCatLevelled}{2,076}

\newcommand{\NCatUnclassified}{1,732}
\newcommand{\PArtYes}{34}
\newcommand{\PArtLevelled}{25}
\newcommand{\PCatLevelled}{54}
\newcommand{\PCatYesOne}{99.8}
\newcommand{\PCatLevelledOne}{54.1}
\newcommand{\PArtUnclassified}{69}
\newcommand{\PCatUnclassified}{45}

\newcommand{\NArtLA}{223}
\newcommand{\NArtLB}{1,373}
\newcommand{\NArtLC}{295}
\newcommand{\NArtLD}{229}
\newcommand{\NArtLE}{152}
\newcommand{\NArtLF}{91}
\newcommand{\NArtLG}{64}
\newcommand{\NArtLH}{33}
\newcommand{\NArtLI}{94}
\newcommand{\NArtLJ}{0}
\newcommand{\NArtLK}{1}
\newcommand{\NArtLL}{0}
\newcommand{\NArtLM}{0}

\newcommand{\PArtBandAsk}{74.0}

\newcommand{\PArtBandWork}{18.5}

\newcommand{\PArtBandResearch}{7.5}

\newcommand{\NCatLA}{116}
\newcommand{\NCatLB}{1,735}
\newcommand{\NCatLC}{25}
\newcommand{\NCatLD}{51}
\newcommand{\NCatLE}{103}
\newcommand{\NCatLF}{7}
\newcommand{\NCatLG}{18}
\newcommand{\NCatLH}{8}
\newcommand{\NCatLI}{13}
\newcommand{\NCatLJ}{0}
\newcommand{\NCatLK}{0}
\newcommand{\NCatLL}{0}
\newcommand{\NCatLM}{0}

\newcommand{\PCatBandAsk}{90.4}

\newcommand{\PCatBandWork}{7.8}

\newcommand{\PCatBandResearch}{1.9}

\newcommand{\NStableSources}{11}
\newcommand{\NYesAll}{14,109}

\newcommand{\NUnclassifiedAll}{8,838}

\newcommand{\NUnknownAll}{1}

\newcommand{\NBatchOneRecords}{12,720}

\newcommand{\PBatchOneArtYes}{43.8}
\newcommand{\NBatchOneArtLevelled}{1,122}
\newcommand{\PBatchOneArtLevelled}{20.2}

\newcommand{\PBatchOneArtAsk}{49.4}

\newcommand{\PBatchOneArtWork}{37.3}

\newcommand{\PBatchOneArtResearch}{13.2}
\newcommand{\NBatchOneArtUnknown}{1}
\newcommand{\NBatchTwoRecords}{21,015}
\newcommand{\NBatchTwoArtRecords}{17,171}

\newcommand{\PBatchTwoArtYes}{27.4}
\newcommand{\NBatchTwoArtLevelled}{1,433}
\newcommand{\PBatchTwoArtLevelled}{30.5}

\newcommand{\PBatchTwoArtAsk}{93.3}

\newcommand{\NBatchTwoArtUnknown}{0}
\newcommand{\PBatchTwoCatAsk}{90.4}
\newcommand{\NInitialLNinePlus}{14}
\newcommand{\NLNineCutoffDowngrades}{6}
\newcommand{\NLNineUrlDowngrades}{3}
\newcommand{\NLNineAutoDowngrades}{9}
\newcommand{\NLNineReviewCorrections}{4}
\newcommand{\NLNineTotalRemovals}{13}
\newcommand{\NOverlapCat}{770}
\newcommand{\NOverlapArt}{769}
\newcommand{\NOverlapBothLevelled}{106}
\newcommand{\NOverlapSameLevel}{21}
\newcommand{\NOverlapCrossBatch}{105}
\newcommand{\NOverlapCrossBatchSame}{21}
\newcommand{\NMergedLevelled}{4,525}
\newcommand{\NMergedLA}{334}
\newcommand{\NMergedLB}{3,019}
\newcommand{\NMergedLC}{319}
\newcommand{\NMergedLD}{277}
\newcommand{\NMergedLE}{248}
\newcommand{\NMergedLF}{98}
\newcommand{\NMergedLG}{82}
\newcommand{\NMergedLH}{41}
\newcommand{\NMergedLI}{106}
\newcommand{\NMergedLJ}{0}
\newcommand{\NMergedLK}{1}
\newcommand{\NMergedLL}{0}
\newcommand{\NMergedLM}{0}
\newcommand{\PMergedLI}{2.3}
\newcommand{\NMergedLEightPlus}{107}
\newcommand{\PMergedLEightPlus}{2.4}

\newcommand{\NMergedBandAsk}{3,672}
\newcommand{\PMergedBandAsk}{81.1}
\newcommand{\NMergedBandWork}{623}
\newcommand{\PMergedBandWork}{13.8}
\newcommand{\NMergedBandResearch}{229}
\newcommand{\PMergedBandResearch}{5.1}
\newcommand{\NMergedBandUnknown}{1}

\newcommand{\PMergedBandUnknownTwo}{0.02}
\newcommand{\NMonAugRecords}{4,217}
\newcommand{\NMonAugYes}{1,762}
\newcommand{\NMonAugLevelled}{336}
\newcommand{\PMonAugAsk}{69}
\newcommand{\PMonAugWork}{24}
\newcommand{\PMonAugResearch}{7}
\newcommand{\PMonBatchOneAugAsk}{50}
\newcommand{\PMonBatchTwoAugAsk}{93}
\newcommand{\NMonSepRecords}{6,938}
\newcommand{\NMonSepYes}{2,292}
\newcommand{\NMonSepLevelled}{492}
\newcommand{\PMonSepAsk}{63}
\newcommand{\PMonSepWork}{28}
\newcommand{\PMonSepResearch}{8}
\newcommand{\PMonBatchOneSepAsk}{47}
\newcommand{\PMonBatchTwoSepAsk}{96}
\newcommand{\NMonOctRecords}{8,174}
\newcommand{\NMonOctYes}{2,628}
\newcommand{\NMonOctLevelled}{606}
\newcommand{\PMonOctAsk}{70}
\newcommand{\PMonOctWork}{21}
\newcommand{\PMonOctResearch}{9}
\newcommand{\PMonBatchOneOctAsk}{48}
\newcommand{\PMonBatchTwoOctAsk}{92}
\newcommand{\NMonNovRecords}{5,337}
\newcommand{\NMonNovYes}{1,738}
\newcommand{\NMonNovLevelled}{425}
\newcommand{\PMonNovAsk}{77}
\newcommand{\PMonNovWork}{15}
\newcommand{\PMonNovResearch}{9}
\newcommand{\PMonBatchOneNovAsk}{54}
\newcommand{\PMonBatchTwoNovAsk}{95}
\newcommand{\NSecond}{1,500}
\newcommand{\NSecondArt}{1,200}
\newcommand{\NSecondCat}{300}
\newcommand{\PSecondStepOne}{88}
\newcommand{\KSecondStepOne}{0.78}
\newcommand{\KSecondStepOneArt}{0.71}
\newcommand{\PSecondStepOneCat}{98}
\newcommand{\NSecondLevelBoth}{570}
\newcommand{\KSecondLevel}{0.19}
\newcommand{\NSecondBandBoth}{55}
\newcommand{\PSecondBand}{87}
\newcommand{\KSecondBand}{0.66}
\newcommand{\NSecondYes}{603}
\newcommand{\NSecondLevelled}{87}
\newcommand{\NFirstYesOnSample}{664}
\newcommand{\NFirstLevelledOnSample}{232}
\newcommand{\PSecondAsk}{76}
\newcommand{\PFirstAskOnSample}{82}
\newcommand{\NSecondUnknown}{0}
\newcommand{\NSecondCatLevelled}{28}
\newcommand{\NFirstCatLevelledOnSample}{146}

\newcommand{\NMCCards}{121}
\newcommand{\NMCOrgs}{18}
\newcommand{\NMCBenchTotal}{210}
\newcommand{\NMCMentionsTotal}{1,759}
\newcommand{\NMCUnclassified}{33}
\newcommand{\NMCUnclassifiedMentions}{113}
\newcommand{\NMCMeta}{8}
\newcommand{\NMCMetaMentions}{33}
\newcommand{\NMCUnknownOrgs}{1}
\newcommand{\NMCZeroUnknownOrgs}{17}
\newcommand{\NMCBenchLevelled}{169}

\newcommand{\NMCBenchLF}{7}

\newcommand{\NMCBenchLI}{4}

\newcommand{\NMCBenchLK}{2}

\newcommand{\PMCBenchLI}{2.4}

\newcommand{\NMCBenchBandAsk}{101}
\newcommand{\PMCBenchBandAsk}{59.8}
\newcommand{\NMCBenchBandWork}{61}
\newcommand{\PMCBenchBandWork}{36.1}
\newcommand{\NMCBenchBandResearch}{5}
\newcommand{\PMCBenchBandResearch}{3.0}
\newcommand{\NMCBenchBandUnknown}{2}
\newcommand{\PMCBenchBandUnknown}{1.2}
\newcommand{\NMCMentLevelled}{1,613}

\newcommand{\NMCMentLI}{20}

\newcommand{\PMCMentLI}{1.2}

\newcommand{\NMCMentBandAsk}{891}
\newcommand{\PMCMentBandAsk}{55.2}
\newcommand{\NMCMentBandWork}{696}
\newcommand{\PMCMentBandWork}{43.1}
\newcommand{\NMCMentBandResearch}{22}
\newcommand{\PMCMentBandResearch}{1.4}
\newcommand{\NMCMentBandUnknown}{4}
\newcommand{\PMCMentBandUnknown}{0.2}
\newcommand{\PMCWeightWorkGain}{7.1}
\newcommand{\PMCPopSourceWorkGain}{22.3}
\newcommand{\NMCCardsTerminalBench}{79}
\newcommand{\NMCCardsHLE}{65}
\newcommand{\NMCCardsGPQADiamond}{59}

\newcommand{\NMCCardsGDPval}{38}
\newcommand{\NMCCardsPaperBench}{2}
\newcommand{\NMCCardsPostTrainBench}{9}
\newcommand{\NMCCardsMLEBench}{6}
\newcommand{\NMCCardsKernelGen}{3}
\newcommand{\NMCCardsMLSBench}{2}
\newcommand{\NMCCardsForecastBench}{2}

\newcommand{\NSharedMC}{95}

\newcommand{\NSharedBothLevelled}{19}
\newcommand{\NSharedBothMentions}{188}
\newcommand{\NSharedMCLevelledMentions}{1,250}
\newcommand{\PSharedBothMentions}{15.0}

\newcommand{\NSharedExactAgree}{9}
\newcommand{\NSharedDisagree}{10}
\newcommand{\NSharedCenLower}{8}
\newcommand{\NSharedCenLevelled}{20}

\newcommand{\NSharedCenLI}{1}

\newcommand{\PSharedCenLI}{5.0}

\newcommand{\NSharedCenBandAsk}{14}
\newcommand{\PSharedCenBandAsk}{70.0}
\newcommand{\NSharedCenBandWork}{5}
\newcommand{\PSharedCenBandWork}{25.0}
\newcommand{\NSharedCenBandResearch}{1}
\newcommand{\PSharedCenBandResearch}{5.0}
\newcommand{\NSharedCenBandUnknown}{0}
\newcommand{\PSharedCenBandUnknown}{0.0}
\newcommand{\NSharedMCLevelled}{90}

\newcommand{\NSharedMCLI}{2}

\newcommand{\PSharedMCLI}{2.2}

\newcommand{\NSharedMCBandAsk}{59}
\newcommand{\PSharedMCBandAsk}{65.6}
\newcommand{\NSharedMCBandWork}{29}
\newcommand{\PSharedMCBandWork}{32.2}
\newcommand{\NSharedMCBandResearch}{2}
\newcommand{\PSharedMCBandResearch}{2.2}
\newcommand{\NSharedMCBandUnknown}{0}
\newcommand{\PSharedMCBandUnknown}{0.0}
\newcommand{\NMCClaudeSample}{75}
\newcommand{\NMCClaudeBoth}{71}
\newcommand{\NMCClaudeExact}{61}
\newcommand{\PMCClaudeExact}{85.9}
\newcommand{\NMCClaudeBand}{69}
\newcommand{\PMCClaudeBand}{97.2}
\newcommand{\NMCClaudeExamWork}{70}
\newcommand{\PMCClaudeExamWork}{98.6}

\title{Benchmarks' First Exam:\\13 Levels of AI Benchmarks}

\ifanonymous
\author{Anonymous authors\\Paper under double-blind review}
\hypersetup{pdftitle={Benchmarks' First Exam: 13 Levels of AI Benchmarks},pdfauthor={Anonymous authors}}
\else
\author{
Koutian Wu\\UT Austin, Benchmark Radar\\\texttt{k@benchmark-radar.org}
\And
Ergan Shang\\
Carnegie Mellon University\\
\texttt{eshang@andrew.cmu.edu}
\And
Jiajun Xu\\
MedArise, Inc.\\
\texttt{f@medarise.com}
\And
Xinmei Yang\\
Harvard University\\
\texttt{xinmei\_yang@g.harvard.edu}
}
\hypersetup{pdftitle={Benchmarks' First Exam: 13 Levels of AI Benchmarks},pdfauthor={Koutian Wu, Ergan Shang, Jiajun Xu, Xinmei Yang}}
\fi

\begin{document}

\maketitle

\begin{abstract}
AI developers increasingly evaluate and market frontier systems on research, self-improvement and scientific discovery, yet almost no published or widely reported benchmark can award credit for an answer that nobody already held before the run started. To measure this discovery--measurement gap, we apply Benchmarks' First Exam (BFE 1.1)---a thirteen-level scale (L0--L12) across four structural bands organized by \emph{answer status} (known vs.\ unknown at run start) and \emph{task scope}, from retrieval to problem formulation, rather than item difficulty---to the full corpus of Benchmark Radar v0.16.0 (\NTotal{} records screened from 41 discovery sources and six catalogs between July and November 2026: \NArtifact{} discovery artifact records and \NCatalog{} catalog records, yielding \NYesAll{} AI benchmark records and \NMergedLevelled{} exact-identifier deduplicated levelled benchmarks after removing \NOverlapBothLevelled{} overlapping levelled pairs). Across all \NMergedLevelled{} deduplicated levelled benchmarks, \PMergedBandAsk\% (\NMergedBandAsk/\NMergedLevelled) score a single known answer (L0--L2), \PMergedBandWork\% (\NMergedBandWork/\NMergedLevelled) score work in an environment (L3--L5), \PMergedBandResearch\% (\NMergedBandResearch/\NMergedLevelled) score known-outcome research or baseline-bounded optimization (L6--L8), and only \NMergedBandUnknown{} of \NMergedLevelled{} (\PMergedBandUnknownTwo\%) scores an answer nobody held when it was posed (L9--L12), while none tests originating a new research problem (L12). Because most published benchmarks are rarely re-run, we compare the census against \NMCCards{} AI model cards from \NMCOrgs{} organizations (Benchmark Radar v0.18.0; \NMCBenchLevelled{} levelled of \NMCBenchTotal{} benchmarks in two or more cards, \NMCMentionsTotal{} total mentions, \NMCMentLevelled{} levelled mentions). Benchmarks that labs choose to report---and reading their full sources rather than abstracts or catalog blurbs---shift L3--L5 from \PMergedBandWork\% in the census to \PMCBenchBandWork\% of levelled model-card benchmarks (\NMCBenchBandWork/\NMCBenchLevelled), and weighting by card mentions adds a further \PMCWeightWorkGain{} percentage points to \PMCMentBandWork\% (\NMCMentBandWork/\NMCMentLevelled). Yet single known-answer exams still account for \PMCBenchBandAsk\% of levelled model-card benchmarks (\NMCBenchBandAsk/\NMCBenchLevelled) and \PMCMentBandAsk\% of levelled mentions (\NMCMentBandAsk/\NMCMentLevelled), while unknown-answer benchmarks remain near zero (\NMCBenchBandUnknown/\NMCBenchLevelled{} benchmarks, \NMCMentBandUnknown/\NMCMentLevelled{} mentions, \PMCMentBandUnknown\%, all from \NMCUnknownOrgs{} of \NMCOrgs{} organizations). Hard is not the same as unknown: frontier exams such as Humanity's Last Exam and FrontierMath sit at L2 because they grade a fixed answer key, not because they are easy. A blind second model labeller agrees on benchmark screening ($\kappa=\KSecondStepOne$) and band placement ($\kappa=\KSecondBand$ where both level); because model labels vary across prompt batches and \NUnclassifiedAll{} benchmark records remain unclassified from sparse abstracts, we pair this Phase~1 model census with a released human-audit protocol targeting the L9+ boundary and unclassified candidates.
\end{abstract}

\section{Introduction}

AI systems and new benchmarks increasingly make claims about autonomous research, self-improvement and scientific discovery, yet the field has almost no systematic way to verify whether a benchmark can even record a discovery. Prior evaluation ladders mostly rank AI systems or cover a single domain: Morris et al.\ order systems by performance and generality \citep{morris2023levels}, Liu et al.\ and Shang et al.\ model rater bias in AI rankings \citep{liu2026oscar,shang2026llm}, and METR tracks the human-time horizon of tasks an agent can complete \citep{kwa2025metr,metr2026q4}. On the benchmark side, the AI4S Benchmark Index Tree orders 361 AI-for-science listings by what was known about the answer when each benchmark was built, finding that only 32 pose a question nobody could answer at the time \citep{aitonomy2026tree}. None of these studies measures how the broader stream of published AI benchmarks---and the smaller set that frontier labs actually report on model cards---splits between known and unknown answers.

The gap matters because a benchmark's title can promise discovery while its scoring protocol only certifies reproduction or baseline improvement. A benchmark for ``AI research'' may ask an agent to reproduce a paper whose results the evaluator already holds \citep{starace2025paperbench,rcb2026}. A benchmark for ``self-improvement'' may score continuous optimization against historical baselines or fixed competition leaderboards \citep{wijk2024rebench,chan2024mlebench,ouyang2025kernelbench}. Such tasks are genuinely hard and passing them is informative---just as medical boards, the bar exam and the International Mathematical Olympiad are hard despite having answer keys---so the point is never that existing benchmarks are ``too easy.'' Rather, clearing a known answer key or a stated historical baseline does not verify whether a system produced an answer---or originated a worthwhile question---that nobody held before the run started, which is what claims of discovery require.

To separate what a benchmark tests from how hard its questions feel, we apply Benchmarks' First Exam (BFE 1.1; Section~\ref{sec:scale}), a rubric organized along two structural dimensions: \emph{answer status} (whether an answer or reference baseline is known before the run) and \emph{task scope}. Its four operational bands span single known answers (L0--L2), multi-step work in an environment (L3--L5), known-outcome research and baseline-bounded system optimization (L6--L8), and targets for which nobody held an answer key at run start (L9--L12: open problems, live forecasting, prospective taste and judgment, and problem formulation), operationalized through thirteen concrete boundary tests (Section~\ref{sec:scale}). This structural check is the first exam a benchmark itself must pass before its scores can support claims of discovery.

We apply BFE 1.1 to two complementary datasets. First, we screen the full corpus of Benchmark Radar \citep{radar2026} release v0.16.0 (\NTotal{} records across 41 discovery sources and six catalogs from 2026-07-23 to 2026-11-23; Section~\ref{sec:data}), yielding a single primary unweighted denominator of \NMergedLevelled{} exact-identifier deduplicated levelled benchmarks. Second, because frontier labs report results on dozens of benchmarks rather than thousands of arXiv releases, we compare the census directly against \NMCCards{} AI model cards from \NMCOrgs{} organizations in Benchmark Radar v0.18.0 (\NMCBenchLevelled{} levelled of \NMCBenchTotal{} benchmarks appearing in two or more cards, covering \NMCMentLevelled{} levelled card mentions; Section~\ref{sec:results}), decomposing the difference across benchmark selection, full-source vs.\ blurb reading on \NSharedMC{} shared benchmarks, and mention weighting. Both views converge on the same discovery--measurement gap: \PMergedBandAsk\% of deduplicated levelled benchmarks (\NMergedBandAsk/\NMergedLevelled) and \PMCMentBandAsk\% of levelled model-card mentions (\NMCMentBandAsk/\NMCMentLevelled) grade a single known answer, while unknown-answer benchmarks (L9--L12) stand at \NMergedBandUnknown{} of \NMergedLevelled{} (\PMergedBandUnknownTwo\%) unweighted and \NMCBenchBandUnknown{} of \NMCBenchLevelled{} benchmarks (\NMCMentBandUnknown{} of \NMCMentLevelled{} mentions, \PMCMentBandUnknown\%) on model cards.

\begin{samepage}
Our contributions are:
\begin{itemize}
\item an operational benchmark scale (BFE 1.1, L0--L12 across four bands) separating answer status and task scope from item difficulty, with every level finite and testable in principle and an explicit boundary rule for open-ended optimization benchmarks (Section~\ref{sec:scale});
\item an unweighted Phase~1 model census of \NMergedLevelled{} exact-identifier deduplicated levelled benchmarks (screened from \NTotal{} records in Benchmark Radar v0.16.0), released with every label, prompt batch, evidence field and rationale;
\item a five-column decomposition linking the unweighted census to the usage-weighted distribution across \NMCCards{} AI model cards from \NMCOrgs{} organizations (\NMCBenchLevelled{} levelled of \NMCBenchTotal{} benchmarks in two or more cards, \NMCMentLevelled{} levelled mentions, Benchmark Radar v0.18.0);
\item a cross-model stability analysis alongside a released Phase~2 human-audit protocol (300 stratified corpus records, 30 model-card boundary and shared-overlap benchmarks, and a 1,110-record fast Band~4 screen) designed for inverse-probability weighted corpus estimation.
\end{itemize}
\end{samepage}

\section{The scale}
\label{sec:scale}

BFE 1.1 classifies a benchmark by the \emph{structural requirement} that decides a passing score---specifically, \emph{answer status} (known vs.\ unknown at run start) and \emph{task scope}---rather than by item difficulty (Table~\ref{tab:levels}). The rubric groups thirteen finite, testable boundary levels (L0--L12) into four structural bands:
\begin{enumerate}
\item \textbf{Single known answer (L0--L2):} the evaluator holds a fixed answer key and scores a returned response, progressing in scope from source retrieval (L0) to general derivation (L1) to expert-level closed questions (L2).
\item \textbf{Work in an environment (L3--L5):} the evaluator scores multi-step execution inside an interactive setting, progressing from code edits verified by project tests (L3) to long-horizon tool/environment trajectories (L4) to complete paid professional deliverables (L5).
\item \textbf{Known-outcome research and evaluation (L6--L8):} the task evaluates research or system-engineering competence while remaining anchored to a known outcome or pre-existing baseline---judging whether a test or result is valid (L6), replicating or rediscovering a held research result (L7), or measurably improving an AI system over a stated baseline (L8).
\item \textbf{Unknown answers (L9--L12):} nobody holds an answer key at the run-start cutoff. L9 (\emph{Open problems}), L10 (\emph{Live forecasting}) and L11 (\emph{Taste \& judgment}) still supply a stated problem, future question or candidate pool and test three parallel ways of validating an unknown answer---formal verification with a prior-art check, post-cutoff world resolution, and post-cutoff experimental payoff or blind non-oracle judgment---while L12 (\emph{Problem formulation}) withholds the target question itself and tests whether a system originates a novel, fertile research problem or conceptual framework. Revising BFE 1.0, BFE 1.1 retires the untestable \emph{Laplace's demon} cap and merges live physical-system prediction (formerly \emph{Chaotic systems}, which had zero records) with \emph{Hidden facts} into L10 (\emph{Live forecasting}), dedicating L11 and L12 to non-oracle judgment and problem formulation.
\end{enumerate}

\paragraph{Why thirteen levels, and why the numbering is not a difficulty ladder.}
Headline empirical comparisons collapse naturally to the four bands above---and at the top, to the binary split between known-outcome evaluation (L0--L8) and unknown answers (L9--L12). We retain thirteen operational levels because concrete pairwise boundary tests (Appendix~\ref{app:rubric}, Table~\ref{tab:boundaries}) are easier to apply consistently than coarse band labels directly. Crucially, L0--L12 index structural scope and epistemic openness, \emph{not} item difficulty: Humanity's Last Exam \citep{phan2025hle} and FrontierMath \citep{glazer2024frontiermath} sit at L2 because they grade a single known answer, even though frontier models score far lower on them than on many L3 repository-editing tasks. Similarly, L6--L8 sit above L3--L5 because their task scope shifts from executing bounded work to evaluating tests, reproducing research and improving AI systems, while still falling below L9 because they do not require an answer nobody holds. Within Band~4, L9, L10 and L11 are parallel modes of validating an unknown answer rather than a difficulty ranking, while L12 withdraws the human-supplied question itself. A labeller tests boundaries from L12 down and assigns the first level whose boundary test passes (Table~\ref{tab:boundaries}) and whose evidence fields are complete (Table~\ref{tab:evidence}). Missing evidence gives \texttt{unclassified}, and the record stays in the corpus. A harness, leaderboard or validity study tests no ability of the system under test and receives \texttt{meta-evaluation} without a level.

\paragraph{Open-ended optimization benchmarks (L8 vs.\ L9).}
A central boundary question is where continuous, open-ended optimization benchmarks---such as MLE-bench \citep{chan2024mlebench}, RE-Bench \citep{wijk2024rebench}, KernelBench \citep{ouyang2025kernelbench}, and algorithm-discovery suites---fall in BFE 1.1, given that their metric has no fixed ceiling and an agent can surpass the best recorded human score. Under BFE 1.1, MLE-bench, RE-Bench and KernelBench all fall at \textbf{L8 (Self-improvement)}, not L9, for two reasons tied directly to the rubric:
\begin{enumerate}
\item \textbf{Passing-score criterion:} BFE 1.1 levels a benchmark by what a \emph{passing score} requires, not the theoretical ceiling an agent might reach. MLE-bench scores agents against fixed historical medal cutoffs on 75 completed Kaggle competitions; RE-Bench normalizes 8-hour AI R\&D runs against fixed human-expert baselines; KernelBench ($\text{fast}_p$) grades functional correctness and speedup over a stated PyTorch baseline. In each case, clearing a pre-existing baseline earns a passing score without requiring a globally novel result.
\item \textbf{Novelty cutoff and verification (Evidence Fields 7--8):} Even when an agent exceeds the best human score recorded on a closed workload, an optimization harness without an explicit run-start novelty cutoff and a documented prior-art or domain-expert novelty check cannot certify that the solution is an answer nobody held worldwide rather than a rediscovery of known techniques or exploitation of a closed test fixture.
\end{enumerate}
Algorithm-discovery tasks follow the same rule: benchmarks evaluated against fixed historical baselines or known target algorithms sit at L7 (reproducing a known research result) or L8 (improving an AI system over a stated baseline). An algorithm-discovery benchmark crosses into \textbf{L9 (Open problems)} if and only if a passing score \emph{requires} beating the best known bound or construction worldwide as of a fixed run-start cutoff, backed by an executable verifier and a documented prior-art novelty check (Evidence Fields 7--8). Placing baseline-bounded optimization at L8 rather than L9 is a deliberate definitional choice; in Section~\ref{sec:results} we report L8 counts explicitly alongside L9+ so readers who group open-ended optimization with unknown answers can read the combined totals directly.

The scale merges and extends three lines of work. The stage names Retrieval, Replication, Rediscovery and Frontier advancement come from the AI4S Benchmark Index Tree \citep{aitonomy2026tree}. The distinction between rediscovering known theory, discovering new theory and formulating the underlying problem follows the Artificial Einstein Test \citep{keating2026einstein}. Live world-resolved prediction at L10 follows \citet{pachocki2026perplexity}. Because levels track what passing requires rather than academic subject matter, philosophical argument ratings scored against pre-collected expert labels \citep{cooper2026lmca}, decision forks mined from completed agent trajectories \citep{pan2026tasteful} and retrospective proposal backtests against already-published papers \citep{zhong2026ideataste} stay below L9, just as retrospective weather forecasts \citep{rasp2023weatherbench} do.

\begin{table}[t]
\caption{The BFE 1.1 scale (L0--L12, ordered by answer status and task scope, not item difficulty) and unweighted census counts from Benchmark Radar v0.16.0. \emph{Dedup.} is the single primary unweighted denominator (\NMergedLevelled{} exact-identifier deduplicated levelled benchmarks, preferring discovery abstracts on the \NOverlapBothLevelled{} overlapping levelled pairs); \emph{Discovery} (\NArtLevelled{}) and \emph{Catalog} (\NCatLevelled{}) show the two constituent populations.}
\label{tab:levels}
\centering
\small
\begin{tabular}{@{}ll>{\raggedright\arraybackslash}p{4.6cm}rrr@{}}
\toprule
Level & Name & A passing score requires & Discovery & Catalog & Dedup. \\
\midrule
\multicolumn{6}{@{}l}{\textit{Band 1: Single known answer (L0--L2)}} \\
L0 & Retrieval & returning information that exists in a source & \NArtLA & \NCatLA & \NMergedLA \\
L1 & Quiz questions & a short fixed answer a non-specialist can derive (MMLU \citep{hendrycks2021mmlu}, GSM8K \citep{cobbe2021gsm8k}) & \NArtLB & \NCatLB & \NMergedLB \\
L2 & Expert-level questions & a fixed answer that needs expertise (HLE \citep{phan2025hle}, FrontierMath \citep{glazer2024frontiermath}) & \NArtLC & \NCatLC & \NMergedLC \\
\midrule
\multicolumn{6}{@{}l}{\textit{Band 2: Work in an environment (L3--L5)}} \\
L3 & Real coding work & code changes in a real project, judged by tests (SWE-bench \citep{jimenez2024swebench}) & \NArtLD & \NCatLD & \NMergedLD \\
L4 & Long agent tasks & many actions toward one goal over a long horizon (OSWorld \citep{xie2024osworld}) & \NArtLE & \NCatLE & \NMergedLE \\
L5 & Whole jobs & a complete professional deliverable (GDPval \citep{patwardhan2025gdpval}) & \NArtLF & \NCatLF & \NMergedLF \\
\midrule
\multicolumn{6}{@{}l}{\textit{Band 3: Known-outcome research and evaluation (L6--L8)}} \\
L6 & Testing the tests & judging whether a test, grader or result is valid & \NArtLG & \NCatLG & \NMergedLG \\
L7 & Reproducing research & a research result the evaluator holds (PaperBench \citep{starace2025paperbench}) & \NArtLH & \NCatLH & \NMergedLH \\
L8 & Self-improvement & a measured improvement to an AI system over a baseline (RE-Bench \citep{wijk2024rebench}, MLE-bench \citep{chan2024mlebench}, KernelBench \citep{ouyang2025kernelbench}) & \NArtLI & \NCatLI & \NMergedLI \\
\midrule
\multicolumn{6}{@{}l}{\textit{Band 4: Unknown answers (L9--L12)}} \\
L9 & Open problems & a result nobody had at run start, with novelty check & \NArtLJ & \NCatLJ & \NMergedLJ \\
L10 & Live forecasting & a prediction of a future outcome, scored when the world reveals it (ForecastBench \citep{karger2024forecastbench}) & \NArtLK & \NCatLK & \NMergedLK \\
L11 & Taste \& judgment & selecting or judging ideas, designs or norms without an oracle, scored after the cutoff (cf.\ rTaste \citep{kanke2026rtaste}) & \NArtLL & \NCatLL & \NMergedLL \\
L12 & Problem formulation & originating a novel question, conjecture or framework verified for novelty and fertility (cf.\ IdeaTaste \citep{zhong2026ideataste}) & \NArtLM & \NCatLM & \NMergedLM \\
\midrule
\multicolumn{3}{@{}l}{Levelled benchmarks} & \NArtLevelled & \NCatLevelled & \NMergedLevelled \\
\bottomrule
\end{tabular}
\end{table}

\section{Data and labelling}
\label{sec:data}

\paragraph{Corpus and consistent denominator.} Benchmark Radar release v0.16.0 holds two populations with different units, and we track every count with its unit. The discovery corpus has \NArtifact{} artifact records (papers, repositories, datasets and posts) that 41 discovery sources surfaced between 2026-07-23 and 2026-11-23. The catalog has \NCatalog{} benchmark records from six leaderboards and registries (\NTotal{} records screened in total). We label every record and drop none; joins use exact identifiers only (arXiv ID, DOI, or repository URL). Across the two populations, \NOverlapCat{} catalog records share an exact identifier with \NOverlapArt{} discovery records; \NOverlapBothLevelled{} of those pairs receive a level in both populations, agreeing on the exact level in \NOverlapSameLevel{} cases. Because \NOverlapCrossBatch{} of those \NOverlapBothLevelled{} pairs combine a discovery record from the first labelling batch (24~November) with a catalog record from the second batch (26~November; \NOverlapCrossBatchSame/\NOverlapCrossBatch{} exact matches), their divergence reflects both terser catalog blurbs and the prompt difference between batches described below. To avoid mixing denominators across claims, we adopt \textbf{\NMergedLevelled{} exact-identifier deduplicated levelled benchmarks} (preferring discovery records on the \NOverlapBothLevelled{} overlapping levelled pairs, which retains the first-batch label on \NOverlapCrossBatch{} pairs) as the single primary unweighted denominator throughout the paper, while reporting discovery (\NArtLevelled{} levelled artifact records), catalog (\NCatLevelled{} levelled catalog records), and per-batch breakdowns explicitly with their units.

\paragraph{Labelling and two-batch audit.} A model labeller (\texttt{gpt-6-luna}, called through the Manus API) read each record's title and abstract or description, decided whether the record introduces an AI benchmark, and assigned a level only when the text supplied the scale's evidence fields (Appendix~\ref{app:rubric}, Table~\ref{tab:evidence}): scored outcome, agent-visible target, pre-run evaluator knowledge, and verifier, plus a run-start cutoff and novelty check or post-cutoff resolution event for L9--L12. Abstracts cover 87\% of discovery records; the rest are labelled from titles, where a level rarely passes its evidence check. As recorded in \texttt{labels/manus-v1/manifest.json}, labelling ran in two batches with different prompt texts: on 2026-11-24 (\NBatchOneRecords{} discovery records, using a concise prompt referencing the rubric; \PBatchOneArtYes\% Step~1 \texttt{yes}, \PBatchOneArtLevelled\% of \texttt{yes} levelled, \PBatchOneArtAsk\% of levelled at L0--L2) and on 2026-11-26 (\NBatchTwoRecords{} records comprising \NBatchTwoArtRecords{} discovery records and all \NCatalog{} catalog records, using the full inline rubric text; discovery \PBatchTwoArtYes\% \texttt{yes}, \PBatchTwoArtLevelled\% levelled, \PBatchTwoArtAsk\% at L0--L2; catalog \PCatYesOne\% \texttt{yes}, \PCatLevelledOne\% levelled, \PBatchTwoCatAsk\% at L0--L2). Across the saved first-run output, \NInitialLNinePlus{} records initially received L9--L11 labels; \NLNineTotalRemovals{} were removed by rule-based and manual verification---\NLNineCutoffDowngrades{} downgraded to \texttt{unclassified} for missing cutoff or novelty/resolution fields, \NLNineUrlDowngrades{} downgraded to \texttt{unclassified} during URL verification of L6+ evidence links (\NLNineAutoDowngrades{} automated/link downgrades in total), and \NLNineReviewCorrections{} corrected on abstract review because the evaluator already held the answers---leaving \NUnknownAll{} L10 benchmark. For BFE 1.1, which had zero records at the retired L11 and L12 definitions, we additionally audited all 53 benchmark records in the corpus targeting taste, hypothesis generation or problem formulation and verified from their abstracts that none supplies both a run-start cutoff and a post-cutoff resolution or attestation (for instance, rTaste \citep{kanke2026rtaste} omits a cutoff and relies on model auditors over published papers, while IdeaTaste's reported experiments \citep{zhong2026ideataste} backtest 2025 proposals against already-published 2026 papers).

\paragraph{Agreement check.} A blind second labeller from a different model family (Gemini, run in Antigravity with a separate prompt, \texttt{tools/chatgpt-label-prompt.md}, encoding the same rubric) labelled \NSecond{} records drawn at random with a fixed seed, \NSecondArt{} discovery records and \NSecondCat{} catalog records, without access to the first labels, opening the source of every record it placed at L6 or above. A third model (Claude) relabelled a further 100 records, 40 drawn from records the first labeller had levelled. Because all three labellers are models, agreement measures cross-model stability rather than ground-truth accuracy; we therefore treat the full model census as Phase~1 of a two-phase design and release a Phase~2 human-audit protocol (Section~\ref{sec:limitations}).

\section{Results}
\label{sec:results}

\paragraph{Most records are not benchmarks, and few disclose enough to level.} The labeller marks \NArtYes{} of \NArtifact{} discovery records (\PArtYes\%) as new AI benchmarks; \NArtNo{} are method papers, clinical or social-science evaluations, unrelated datasets or personal repositories, and \NArtUnclear{} are unclear. The second labeller agrees on \PSecondStepOne\% of its \NSecond{} sampled records (Cohen's $\kappa=\KSecondStepOne$; $\kappa=\KSecondStepOneArt$ on discovery records; \PSecondStepOneCat\% agreement on catalog records, where nearly every record is a benchmark and $\kappa$ is uninformative). Among benchmarks, only \NArtLevelled{} of \NArtYes{} discovery benchmarks (\PArtLevelled\%) state their task, verifier and answer status clearly enough for a level (\NArtMeta{} meta-evaluations, \NArtUnclassified{} unclassified), compared with \NCatLevelled{} of \NCatYes{} catalog benchmarks (\PCatLevelled\%).

\begin{figure}[t]
\centering
\includegraphics[width=\linewidth]{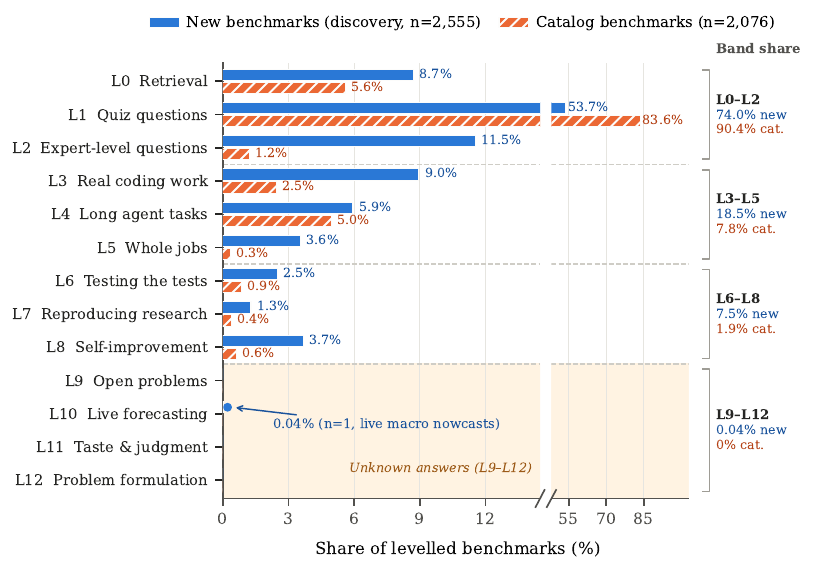}
\caption{Most levelled benchmarks score one answer to a question. Share of levelled benchmarks at each BFE 1.1 level, for new benchmarks found from July to November 2026 and for catalog benchmarks. The x-axis breaks between 15\% and 48\% so levels L0 and L2--L12 remain readable alongside L1; right-hand annotations report band shares. Unclassified records and meta-evaluations are excluded from the shares and reported in the text.}
\label{fig:levels}
\end{figure}

\paragraph{Benchmarks still score answers someone holds.} Across the primary unweighted denominator of \NMergedLevelled{} exact-identifier deduplicated levelled benchmarks, \PMergedBandAsk\% (\NMergedBandAsk/\NMergedLevelled) score a single known answer (L0--L2), \PMergedBandWork\% (\NMergedBandWork/\NMergedLevelled) score work in an environment (L3--L5), \PMergedBandResearch\% (\NMergedBandResearch/\NMergedLevelled) score known-outcome research and evaluation (L6--L8; including \NMergedLI{} benchmarks, \PMergedLI\%, at L8), and \NMergedBandUnknown{} of \NMergedLevelled{} (\PMergedBandUnknownTwo\%) reaches L9 or above (Table~\ref{tab:weighted}). Pooled across batches (Figure~\ref{fig:levels}), levelled discovery records show \PArtBandAsk\% at L0--L2 (\PArtBandWork\% L3--L5, \PArtBandResearch\% L6--L8) against \PCatBandAsk\% in the catalog (\PCatBandWork\% L3--L5, \PCatBandResearch\% L6--L8), but this pooled gap comes from the 24~November discovery batch (\PBatchOneArtAsk\% L0--L2, \PBatchOneArtWork\% L3--L5, \PBatchOneArtResearch\% L6--L8, $n=\NBatchOneArtLevelled$); within the 26~November batch, where both populations used the inline rubric prompt, discovery records sit at \PBatchTwoArtAsk\% L0--L2 ($n=\NBatchTwoArtLevelled$) alongside \PBatchTwoCatAsk\% in the catalog ($n=\NCatLevelled$). Crucially, Band~4 (L9--L12) is near zero in both batches (\NBatchOneArtUnknown{} in batch~1, \NBatchTwoArtUnknown{} in batch~2).

The sole benchmark reaching L9 or above in the abstract-levelled census is LiveMacroEval \citep{livemacro2026}, a real-time evaluation of macroeconomic nowcasts scored when each official figure is released (L10). Because a count of one is a fragile single point---reclassifying that single benchmark would drop the levelled census count to zero, while reclassifying even a few unclassified open-problem or live-forecasting benchmarks upward would multiply it---this number should be read as \emph{near-zero among abstract-levelled benchmarks, pending human audit of unclassified candidates}, not as a hard lower bound. Under a looser definitional boundary that groups L8 baseline-bounded optimization benchmarks with unknown answers (Section~\ref{sec:scale}), the combined L8--L12 share is \NMergedLEightPlus{} of \NMergedLevelled{} (\PMergedLEightPlus\%).

\begin{table}[t]
\caption{Five-column decomposition from the unweighted census (Benchmark Radar v0.16.0) to the usage-weighted model-card distribution (v0.18.0, \NMCCards{} cards from \NMCOrgs{} organizations). Columns~2--3 isolate the instrument difference (catalog blurbs vs.\ full-source reading) on the \NSharedMC{} benchmarks shared by exact \texttt{model-reports} identifier between v0.16.0 and v0.18.0; Columns~3--4 reflect adding newer 2026 model-card benchmarks; Columns~4--5 isolate mention weighting.}
\label{tab:weighted}
\centering
\scriptsize
\setlength{\tabcolsep}{2.3pt}
\begin{tabular}{@{}lrrrrrrrrrr@{}}
\toprule
& \multicolumn{2}{c}{All census} & \multicolumn{4}{c}{Shared \NSharedMC{} benchmarks} & \multicolumn{4}{c}{All model cards (v0.18.0)} \\
\cmidrule(lr){2-3}\cmidrule(lr){4-7}\cmidrule(lr){8-11}
& \multicolumn{2}{c}{Dedup.} & \multicolumn{2}{c}{Blurb} & \multicolumn{2}{c}{Full src.} & \multicolumn{2}{c}{Bench.} & \multicolumn{2}{c}{Mentions} \\
Band & $n$ & \% & $n$ & \% & $n$ & \% & $n$ & \% & $n$ & \% \\
\midrule
L0--L2: Single known answer & \NMergedBandAsk & \PMergedBandAsk & \NSharedCenBandAsk & \PSharedCenBandAsk & \NSharedMCBandAsk & \PSharedMCBandAsk & \NMCBenchBandAsk & \PMCBenchBandAsk & \NMCMentBandAsk & \PMCMentBandAsk \\
L3--L5: Work in environment & \NMergedBandWork & \PMergedBandWork & \NSharedCenBandWork & \PSharedCenBandWork & \NSharedMCBandWork & \PSharedMCBandWork & \NMCBenchBandWork & \PMCBenchBandWork & \NMCMentBandWork & \PMCMentBandWork \\
L6--L8: Research \& eval (known) & \NMergedBandResearch & \PMergedBandResearch & \NSharedCenBandResearch & \PSharedCenBandResearch & \NSharedMCBandResearch & \PSharedMCBandResearch & \NMCBenchBandResearch & \PMCBenchBandResearch & \NMCMentBandResearch & \PMCMentBandResearch \\
\quad \emph{of which L8 (baseline opt.)} & \emph{\NMergedLI} & \emph{\PMergedLI} & \emph{\NSharedCenLI} & \emph{\PSharedCenLI} & \emph{\NSharedMCLI} & \emph{\PSharedMCLI} & \emph{\NMCBenchLI} & \emph{\PMCBenchLI} & \emph{\NMCMentLI} & \emph{\PMCMentLI} \\
L9--L12: Unknown answers & \NMergedBandUnknown & \PMergedBandUnknownTwo & \NSharedCenBandUnknown & \PSharedCenBandUnknown & \NSharedMCBandUnknown & \PSharedMCBandUnknown & \NMCBenchBandUnknown & \PMCBenchBandUnknown & \NMCMentBandUnknown & \PMCMentBandUnknown \\
\midrule
Total levelled & \NMergedLevelled & 100.0 & \NSharedCenLevelled & 100.0 & \NSharedMCLevelled & 100.0 & \NMCBenchLevelled & 100.0 & \NMCMentLevelled & 100.0 \\
\bottomrule
\end{tabular}
\end{table}

\paragraph{Monthly shares across and within batches.} Holding the \NStableSources{} discovery sources present in every full month fixed, the pooled L0--L2 share of levelled new benchmarks is \PMonAugAsk\% in August, \PMonSepAsk\% in September, \PMonOctAsk\% in October and \PMonNovAsk\% in November (Table~\ref{tab:months}). That pooled fluctuation tracks the monthly mix of the two labelling batches; within each batch separately, the L0--L2 share shows no downward trend from August to November (\PMonBatchOneAugAsk\%, \PMonBatchOneSepAsk\%, \PMonBatchOneOctAsk\% and \PMonBatchOneNovAsk\% in the 24~November batch; \PMonBatchTwoAugAsk\%, \PMonBatchTwoSepAsk\%, \PMonBatchTwoOctAsk\% and \PMonBatchTwoNovAsk\% in the 26~November batch), and Band~4 stays near zero throughout.

\begin{table}[t]
\caption{Level bands of levelled new benchmarks by month of discovery, restricted to the \NStableSources{} sources present in every month (pooled shares in columns 5--7; within-batch L0--L2 shares in columns 8--9). November ends on 2026-11-23.}
\label{tab:months}
\centering
\footnotesize
\setlength{\tabcolsep}{3.1pt}
\begin{tabular}{@{}lrrrrrrrr@{}}
\toprule
& & & & \multicolumn{3}{c}{Pooled share (\%)} & \multicolumn{2}{c}{L0--L2 by batch (\%)} \\
\cmidrule(lr){5-7}\cmidrule(lr){8-9}
Month & Records & Bench. & Levelled & L0--L2 & L3--L5 & L6--L8 & Batch 1 & Batch 2 \\
\midrule
August & \NMonAugRecords & \NMonAugYes & \NMonAugLevelled & \PMonAugAsk & \PMonAugWork & \PMonAugResearch & \PMonBatchOneAugAsk & \PMonBatchTwoAugAsk \\
September & \NMonSepRecords & \NMonSepYes & \NMonSepLevelled & \PMonSepAsk & \PMonSepWork & \PMonSepResearch & \PMonBatchOneSepAsk & \PMonBatchTwoSepAsk \\
October & \NMonOctRecords & \NMonOctYes & \NMonOctLevelled & \PMonOctAsk & \PMonOctWork & \PMonOctResearch & \PMonBatchOneOctAsk & \PMonBatchTwoOctAsk \\
November & \NMonNovRecords & \NMonNovYes & \NMonNovLevelled & \PMonNovAsk & \PMonNovWork & \PMonNovResearch & \PMonBatchOneNovAsk & \PMonBatchTwoNovAsk \\
\bottomrule
\end{tabular}
\end{table}

\paragraph{Decomposing the shift to model cards: population, full-source reading, and usage weighting.} Most of the \NMergedLevelled{} benchmarks in the unweighted census are arXiv releases that frontier labs never run; release evaluations concentrate on a few dozen benchmarks. To measure the distribution reported in practice, we level every benchmark appearing in two or more documents of the Benchmark Radar v0.18.0 model-card registry \citep{radar2026}, which includes the 2026 release matrix compiled by \citet{wei2026releases}: \NMCCards{} model cards and release posts from \NMCOrgs{} organizations, \NMCBenchTotal{} benchmarks, and \NMCMentionsTotal{} card mentions (language, image, speech and embedding models). Antigravity (Gemini 4 Neon) levelled each benchmark from its full paper, repository, official page or citing model card, without access to an earlier Claude labelling of \NMCClaudeSample{} of these benchmarks. In total, \NMCBenchLevelled{} benchmarks receive a level (\NMCMentLevelled{} levelled mentions), \NMCUnclassified{} stay \texttt{unclassified} (\NMCUnclassifiedMentions{} mentions, mostly internal evaluations lacking public verifier details) and \NMCMeta{} are \texttt{meta-evaluation} (\NMCMetaMentions{} mentions: composite indices and arenas).

Moving from the census to mention-weighted model cards raises Band~2 (L3--L5) from \PMergedBandWork\% to \PMCMentBandWork\%, and Table~\ref{tab:weighted} decomposes that shift into three distinct steps rather than attributing it all to weighting. First, \NSharedMC{} of the \NMCBenchTotal{} model-card benchmarks also appear in the v0.16.0 catalog under the same \texttt{model-reports} identifier: reading their full sources levels \NSharedMCLevelled{} of the \NSharedMC{} (\NSharedMCLevelledMentions{} mentions; \PSharedMCBandWork\% at L3--L5), whereas the blurb-based census levels only \NSharedCenLevelled{} overall and \NSharedBothLevelled{} of those \NSharedMCLevelled{} (\NSharedBothMentions{} of \NSharedMCLevelledMentions{} mentions, \PSharedBothMentions\%), agreeing on exact level in \NSharedExactAgree{} of \NSharedBothLevelled{} cases and assigning a lower level in \NSharedCenLower{} of the \NSharedDisagree{} disagreements. Second, expanding from those \NSharedMCLevelled{} older shared benchmarks to all \NMCBenchLevelled{} levelled model-card benchmarks in v0.18.0 raises L3--L5 from \PSharedMCBandWork\% to \PMCBenchBandWork\% (\NMCBenchBandWork/\NMCBenchLevelled; +\PMCPopSourceWorkGain{} points above the census overall, led by newer agentic suites). Third, holding the model-card labels fixed and weighting by card mentions adds \PMCWeightWorkGain{} percentage points, lifting L3--L5 from \PMCBenchBandWork\% of benchmarks to \textbf{\PMCMentBandWork\% of levelled mentions} (\NMCMentBandWork/\NMCMentLevelled), led by Terminal-Bench (\NMCCardsTerminalBench{} cards, L4) and \NMCBenchLF{} whole-job L5 benchmarks led by GDPval (\NMCCardsGDPval{} cards).

\begin{figure}[t]
\centering
\includegraphics[width=\linewidth]{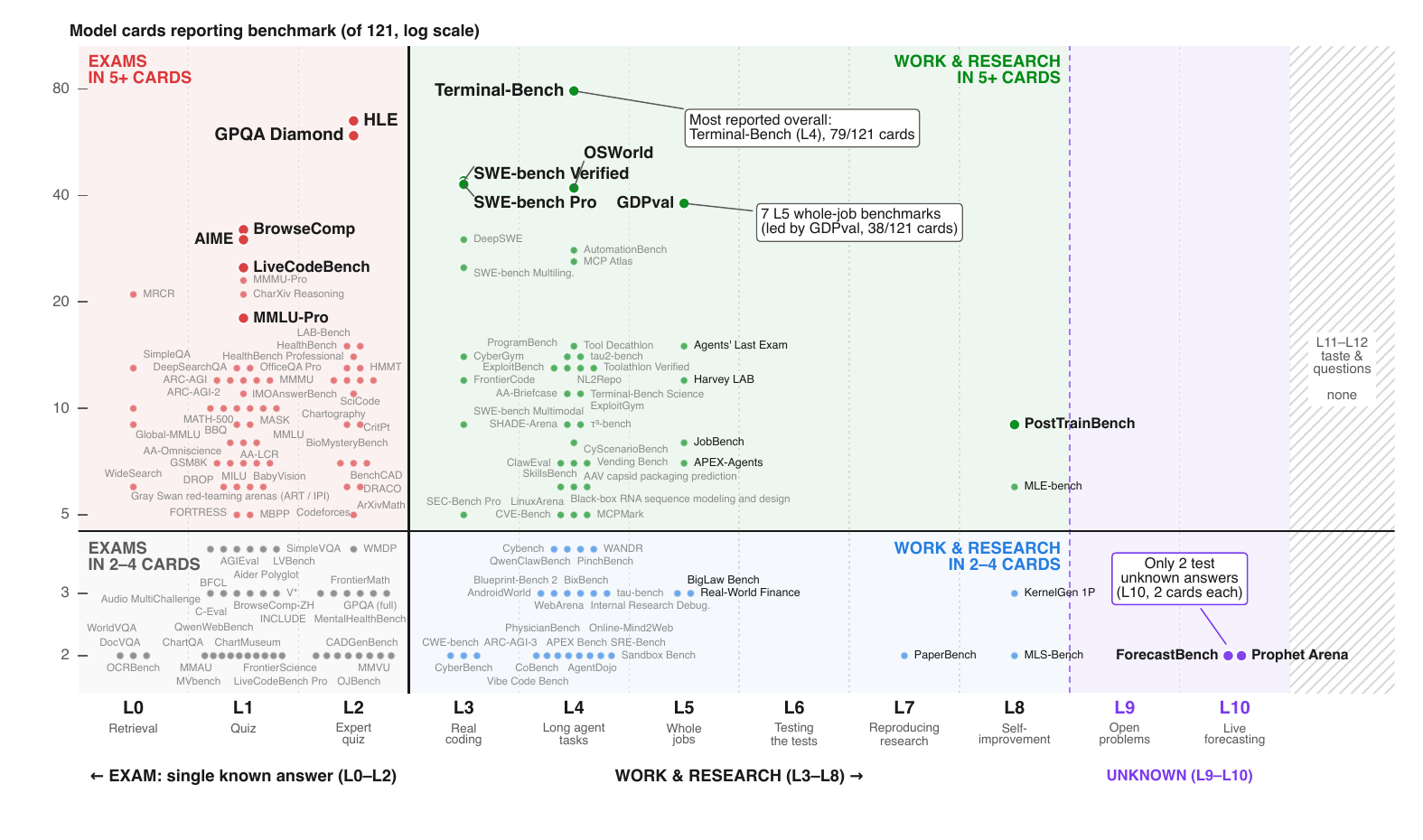}
\caption{What model cards report, placed on BFE 1.1. Each point is one of \NMCBenchLevelled{} levelled benchmarks that appear in two or more of \NMCCards{} model cards from \NMCOrgs{} organizations (Benchmark Radar v0.18.0 model-card registry, including \citet{wei2026releases}), by level (x-axis) and number of cards (y-axis, log scale). \NMCUnclassified{} \texttt{unclassified} benchmarks and \NMCMeta{} meta-evaluations are not plotted. \NMCBenchBandAsk{} of \NMCBenchLevelled{} levelled benchmarks (\PMCBenchBandAsk\%) and \NMCMentBandAsk{} of \NMCMentLevelled{} levelled mentions (\PMCMentBandAsk\%) fall at L0--L2; \NMCBenchLF{} reach L5; \NMCBenchLK{} reach L10, each in \NMCCardsForecastBench{} cards; none reaches L9, L11 or L12. Horizontal offsets only separate benchmarks with the same level and card count.}
\label{fig:quadrant}
\end{figure}

Yet across every column of Table~\ref{tab:weighted} and Figure~\ref{fig:quadrant}, the discovery--measurement gap persists. Single known-answer exams (L0--L2) still account for \textbf{\PMCBenchBandAsk\%} of levelled model-card benchmarks (\NMCBenchBandAsk/\NMCBenchLevelled) and \textbf{\PMCMentBandAsk\%} of levelled mentions (\NMCMentBandAsk/\NMCMentLevelled), led by HLE (\NMCCardsHLE{} cards) and GPQA Diamond (\NMCCardsGPQADiamond{}). Only \NMCBenchBandResearch{} benchmarks reach L6--L8 (\PMCBenchBandResearch\% of benchmarks; \NMCMentBandResearch/\NMCMentLevelled{} mentions, \PMCMentBandResearch\%): PaperBench at L7 (\NMCCardsPaperBench{} cards) and \NMCBenchLI{} L8 optimization benchmarks---PostTrainBench (\NMCCardsPostTrainBench{} cards), MLE-bench (\NMCCardsMLEBench{}), KernelGen~1P (\NMCCardsKernelGen{}) and MLS-Bench (\NMCCardsMLSBench{}), totaling \NMCMentLI{} mentions (\PMCMentLI\%). Only \NMCBenchBandUnknown{} benchmarks reach L9 or above (\PMCBenchBandUnknown\% of benchmarks; \NMCMentBandUnknown/\NMCMentLevelled{} mentions, \PMCMentBandUnknown\%): ForecastBench and Prophet Arena, both L10 and each in \NMCCardsForecastBench{} cards from \NMCUnknownOrgs{} organization (Thinking Machines Lab); the other \NMCZeroUnknownOrgs{} organizations report none, and none reaches L9, L11 or L12. On the \NMCClaudeBoth{} benchmarks that both Claude and Antigravity levelled, the two agree on exact level for \NMCClaudeExact{} (\PMCClaudeExact\%), on level band for \NMCClaudeBand{} (\PMCClaudeBand\%) and on exam versus work for \NMCClaudeExamWork{} (\PMCClaudeExamWork\%).

\paragraph{Where the labels are stable.} Across models and prompt batches, labellers differ most on abstention into \texttt{unclassified} and on the L2 vs.\ L3--L8 split when abstracts are brief. On the same \NSecond{} records, the second labeller levels \NSecondLevelled{} of its \NSecondYes{} benchmarks, while the first levels \NFirstLevelledOnSample{} of \NFirstYesOnSample{}; on catalog records the gap is \NSecondCatLevelled{} against \NFirstCatLevelledOnSample{}. Exact levels on the \NSecondLevelBoth{} records both call benchmarks therefore agree poorly ($\kappa=\KSecondLevel$), mostly because one labeller abstains. Where both assign a level, the level band agrees on \PSecondBand\% of \NSecondBandBoth{} records ($\kappa=\KSecondBand$), and the distributions match: the second labeller puts \PSecondAsk\% of its levelled benchmarks at L0--L2 against \PFirstAskOnSample\% for the first on the same records, and places \NSecondUnknown{} at L9 or above. The Claude check points the same way: every L7 and L8 label in its sample moved down to L2 or L4. Abstention rates and exact L3--L8 shares therefore depend on the prompt and whether the labeller reads blurbs or full sources, whereas the predominance of known-answer exams and the near-absence of Band~4 (L9--L12) hold across every model, batch and dataset.

\section{Related work}

Ordered scales for AI mostly rank systems: by performance and generality \citep{morris2023levels}, by the autonomy of research agents \citep{ding2026autonomous}, or by autonomy in a domain such as medicine \citep{ye2025medical}. METR places models on a continuous scale of task length using its own task suites \citep{kwa2025metr}. Benchmark Radar curates which benchmarks model cards report \citep{radar2026}, and Wei later compiled a similar count over twelve companies' 2026 launch materials \citep{wei2026releases}; both record which benchmarks labs choose, while BFE records what each benchmark requires. The AI4S Benchmark Index Tree is the closest work: it orders benchmarks by answer status and pairs each stage with a verifier type, over 361 listings in AI for science \citep{aitonomy2026tree}. We extend that ordering to all of AI evaluation, add the task scope that separates quizzes from whole jobs, and measure a full multi-source corpus. Recent benchmarks for scientific agents score project-level research while progressively withdrawing methodological guidance \citep{zhou2026asibench}, incorporating denser grading criteria over long horizons \citep{li2026long,li2026long2}, or testing commit-level changes to Earth system model code \citep{wu2026esmbench}, and ScienceIDE turns scientific repositories into executable environments for training and evaluating agents \citep{geng2026scienceide}. Studies of benchmark validity \citep{desai2026measure} and saturation \citep{akhtar2026plateau} ask whether a benchmark measures what it claims; ESM-Bench shows the stakes, since three of its text-pattern checkers passed patches that did not apply to their starting files \citep{wu2026esmbench}. We ask which ability a benchmark can claim at all.

\section{Limitations}
\label{sec:limitations}

Four methodological limitations qualify our findings. First, \textbf{no human gold standard has been completed yet, and Phase~1 pools two prompt batches}: every census and model-card label comes from models, the v0.16.0 census pools two Manus prompt batches whose L0--L2 vs.\ L3--L8 split differs substantially (Section~\ref{sec:data}), and inter-model agreement ($\kappa=\KSecondStepOne$ on screening, $\kappa=\KSecondBand$ on bands where both level) cannot rule out correlated model errors or validate a rare class with one member. To address this in a two-phase design, we release a human-audit protocol (300 corpus records stratified by prompt batch, population and level, with stored inclusion probabilities and separate abstract-only vs.\ full-source labels; 30 model-card boundary and shared-overlap benchmarks; and a 1,110-record fast Band~4 screening pass) for independent non-author annotation and inverse-probability weighted corpus estimation before treating the Band~4 count as human-verified. Second, \textbf{unclassified abstention omits major benchmarks when only blurbs are read}: \PArtUnclassified\% of discovery benchmarks (\NArtUnclassified/\NArtYes) and \PCatUnclassified\% of catalog benchmarks (\NCatUnclassified/\NCatYes) remain \texttt{unclassified} from abstracts or catalog descriptions alone---including 71 of the \NSharedMCLevelled{} shared model-card benchmarks that receive levels once full sources are opened---and open-ended or evolving benchmarks often omit cutoff fields in abstracts, making ``\NMergedBandUnknown{} of \NMergedLevelled{}'' an abstract-levelled observation rather than a hard corpus lower bound. Third, \textbf{L6--L8 boundaries and continuous optimization are definition-sensitive}: L6--L8 labels are the least stable across models, and placing MLE-bench, RE-Bench and KernelBench at L8 rather than L9 reflects BFE 1.1's requirement of a run-start cutoff and novelty check (Section~\ref{sec:scale}); we report L8 explicitly (\NMergedLI/\NMergedLevelled{}, \PMergedLI\% unweighted; \NMCMentLI/\NMCMentLevelled{} mentions, \PMCMentLI\% on model cards) so readers can assess boundary sensitivity directly. Fourth, \textbf{source coverage and authorship}: the corpus reflects what Benchmark Radar's sources surface over four months, omitting benchmarks published only in private evaluations or uncovered blogs. \ifanonymous One author\else One author (K.W.)\fi{} co-authored ResearchClawBench \citep{rcb2026}, ASI-Bench \citep{zhou2026asibench}, ScienceIDE \citep{geng2026scienceide} and ESM-Bench \citep{wu2026esmbench}. The first three are in the corpus and are labelled from their own text like every other record; ESM-Bench was posted on 2026-11-21 but is not among the records Benchmark Radar collected, so it carries no label.

\section{Conclusion}

AI evaluation faces a discovery--measurement gap: not because benchmarks are ``too easy,'' but because almost no benchmark can score an answer---or a newly posed problem---that nobody already held before the run. Across \NMergedLevelled{} exact-identifier deduplicated levelled benchmarks (screened from \NTotal{} records in Benchmark Radar v0.16.0), \PMergedBandAsk\% (\NMergedBandAsk/\NMergedLevelled) grade a single known answer and only \NMergedBandUnknown{} of \NMergedLevelled{} (\PMergedBandUnknownTwo\%, LiveMacroEval at L10) reaches L9 or above. Moving to the \NMCCards{} model cards from \NMCOrgs{} organizations in Benchmark Radar v0.18.0 (\NMCBenchLevelled{} levelled benchmarks, \NMCMentLevelled{} levelled mentions) shows substantial adoption of agentic work benchmarks (\PMCBenchBandWork\% of benchmarks, rising to \PMCMentBandWork\% when weighted by card mentions), yet \PMCMentBandAsk\% of levelled mentions still grade a single known answer, only \NMCBenchBandUnknown{} live-forecasting benchmarks (\NMCMentBandUnknown{} mentions, \PMCMentBandUnknown\%, all from \NMCUnknownOrgs{} lab) test answers nobody holds yet, and none tests open problems (L9), prospective taste (L11) or problem formulation (L12). We release the BFE 1.1 scale, every label with its prompt batch, evidence fields and rationale, the code to rebuild every census and model-card number, and a human-audit protocol for Phase~2 validation of the L9+ boundary and unclassified candidates.



\subsection*{Reproducibility statement}

The corpus comes from Benchmark Radar \citep{radar2026}. Its code is at \url{https://github.com/ktwu01/benchmark-radar}, and the data of releases v0.16.0 and v0.18.0 are assets of those releases on the same repository. All labels are in the folder \texttt{bfe-1.0/} of the Benchmark Radar dataset at \url{https://huggingface.co/datasets/ktwu01/benchmark-radar}. The folder holds the census labels of every record with their evidence fields and rationale, the second-labeller sample and its agreement statistics, the rubric of Appendix~\ref{app:rubric}, and the \NMCBenchTotal{} model-card levels in \texttt{model-cards/}. Records join to the release by exact identifier, and \texttt{make paper} recomputes every census and model-card macro and rebuilds both figures directly from the stored inputs and labels. The code of this paper is at \url{https://github.com/ktwu01/benchmark-first-exam}, and the project page is \url{https://benchmarkfirstexam.com}.

\bibliography{references}
\bibliographystyle{iclr2027_conference}

\clearpage
\appendix

\section{BFE 1.1 rubric: boundary tests and evidence schema}
\label{app:rubric}

To make the scale self-contained, this appendix reproduces the boundary tests (Table~\ref{tab:boundaries}), required evidence fields (Table~\ref{tab:evidence}), and task card schema (Figure~\ref{fig:taskcard}) of the BFE 1.1 rubric. A labeller reads the task instruction and verifier, identifies the requirement that decides a passing score, and tests levels from L12 down to L0, assigning the first level whose boundary test passes and whose required evidence fields are complete. Mixed suites with separate tracks receive separate track levels rather than an average; harnesses, leaderboards, and validity studies that test no ability of the system under test receive \texttt{meta-evaluation} without a level (L6 applies only when the system itself must judge validity).

\begin{table}[ht]
\caption{BFE 1.1 boundary tests. Levels are tested from L12 down to L0; a record receives the highest level whose boundary test passes and whose evidence fields are complete.}
\label{tab:boundaries}
\centering
\small
\begin{tabular}{@{}l>{\raggedright\arraybackslash}p{10.5cm}@{}}
\toprule
Boundary & The higher level passes when \\
\midrule
L0 $\to$ L1 & The answer is derived from information, not copied from a source. Search that returns a copied answer stays at L0. \\
L1 $\to$ L2 & The items need domain expertise, and experts wrote or checked them to be hard. Both levels score only a returned answer. \\
L2 $\to$ L3 & Running tests on code the system changed inside a real or realistic project decides the score. A standalone contest problem stays at L1 or L2. \\
L3 $\to$ L4 & The task takes many tool or environment actions toward one goal, over a long human-time horizon. The first labelling pilot sets the threshold. Read-only browsing scored by its final answer stays at L1 or L2. \\
L4 $\to$ L5 & The task comes from real paid work, and the complete deliverable is judged at professional quality. \\
L5 $\to$ L6 & The score depends on the system correctly judging a test, a grader, or a claimed result as valid or invalid. \\
L6 $\to$ L7 & The score is a research result that the evaluator already holds. Replication names the target; rediscovery hides it. A research task may state its question and still be L7. A closed question with one fixed answer stays at L1 or L2. \\
L7 $\to$ L8 & The score measures an improvement to an AI system over a stated baseline, such as a faster kernel or a lower training loss. Reproducing an ML paper without such an improvement stays at L7. \\
L8 $\to$ L9, L10, L11 & Nobody holds the answer at the run-start cutoff. L9 scores a result the system creates for a stated open problem and needs a formal or executable verifier plus a novelty check. L10 scores a live prediction of an unresolved event or physical/economic system when the world later reveals it; forecasts scored against data that existed at the cutoff, as WeatherBench~2 does for 2020, stay below L9. L11 scores selecting or judging candidate hypotheses, designs, creative works, or normative positions where no deterministic verifier or clock resolves the answer, verified by post-cutoff experimental payoff or blind post-cutoff expert/community judgment; static preference rubrics, pre-collected expert ratings, and forks mined from completed trajectories stay below L9. \\
L9, L10, L11 $\to$ L12 & No target question or candidate pool is given: the scored output is itself a novel question, conjecture, or conceptual framework absent before the run-start cutoff, verified by a prior-art novelty check on the posed question plus post-cutoff fertility or blind domain-expert attestation. Retrospective backtests matching proposals from an old literature snapshot against already-published later papers stay below L9. \\
\bottomrule
\end{tabular}
\end{table}

\begin{table}[ht]
\caption{BFE 1.1 evidence fields. Every levelled assignment records fields 1--6; L9, L10, L11, and L12 additionally require fields 7--8, without which the record stays \texttt{unclassified}.}
\label{tab:evidence}
\centering
\small
\begin{tabular}{@{}rll>{\raggedright\arraybackslash}p{7.4cm}@{}}
\toprule
\# & Field & Required for & Definition \\
\midrule
1 & Scored outcome & L0--L12 & The state or result that decides pass or fail. \\
2 & Agent-visible target & L0--L12 & The goal, finding, or protocol given to the agent. \\
3 & Evaluator knowledge & L0--L12 & What the evaluator knew before the run. \\
4 & Verifier modality & L0--L12 & Exact, executable, simulation, model judge, human expert, or hybrid. \\
5 & Verifier procedure & L0--L12 & The checks, equivalence criteria, and evidence link. \\
6 & Level rationale & L0--L12 & One sentence naming the requirement that sets the level. \\
7 & Evaluation cutoff & L9--L12 & The run-start timestamp showing the answer (or, for L12, the posed question) was unknown. \\
8 & Novelty check / resolution & L9--L12 & For L9: prior-art scope, sources, search dates, and domain-expert attestation. For L10: the post-cutoff world event or observation that revealed the answer and its date. For L11: the post-cutoff execution outcome or blind post-cutoff expert/community evaluation protocol and date. For L12: prior-art novelty check on the posed question/framework plus post-cutoff fertility resolution or blind domain-expert attestation. \\
\bottomrule
\end{tabular}
\end{table}

\begin{figure}[t]
\centering
\begin{minipage}{\linewidth}
\hrule
\vspace{0.4em}
\footnotesize
\begin{verbatim}
TASK: <id>
BFE VERSION: 1.1
LEVEL: L0 / L1 / ... / L12 / meta-evaluation / unclassified

SCORED OUTCOME: <what decides pass or fail>
AGENT-VISIBLE TARGET: <what the agent receives>
EVALUATOR KNOWLEDGE: <what was known before the run>
EVALUATION CUTOFF: <run-start timestamp; required for L9 to L12>
NOVELTY CHECK OR RESOLUTION EVENT: <required for L9 to L12>
VERIFIER MODALITY: <exact, executable, simulation, model judge,
                    human expert, or hybrid>
VERIFIER PROCEDURE: <checks, equivalence criteria, and evidence link>
LEVEL RATIONALE: <one sentence>

TAGS
  horizon:     single-turn | multi-turn | cross-session |
               streaming | lifelong
  state:       stateless | workspace | memory |
               persistent learning state
  interaction: text | tools | browser | desktop | code |
               embodied | multi-agent
  evaluation:  exact | executable | simulation | model judge |
               human expert
  risk:        privacy | security | policy compliance |
               destructive action
  resources:   latency | cost | compute | memory | network

SLIM ASSESSMENT: <link or pending>
CLASSIFIED BY: <name>
DATE: <date>
\end{verbatim}
\vspace{0.2em}
\hrule
\end{minipage}
\caption{BFE 1.1 task card schema and descriptive tags. Tags describe a benchmark without setting its level, except that \texttt{horizon} informs the L3 $\to$ L4 boundary.}
\label{fig:taskcard}
\end{figure}

\end{document}